\documentclass[letterpaper, 10 pt, conference]{ieeeconf}  

\IEEEoverridecommandlockouts                              

\usepackage{cite}
\usepackage{amsmath,amssymb,amsfonts}
\usepackage{algorithmic}
\usepackage{graphicx}
\usepackage{textcomp}
\usepackage{xcolor}
\usepackage{hyperref} 
\usepackage[caption=false,font=normalsize,labelfont=sf,textfont=sf]{subfig}
\usepackage[T1]{fontenc}

\usepackage{booktabs}
\usepackage{multirow}
\usepackage[table]{xcolor}

\definecolor{tableheader}{HTML}{D9E5F2}
\definecolor{sectionheader}{HTML}{B4C7E7}
\definecolor{randomrow}{HTML}{EEEEEE}
\newcommand{\IPRow}{}
\newcommand{\LTwoRow}{}

\def\BibTeX{{\rm B\kern-.05em{\sc i\kern-.025em b}\kern-.08em
    T\kern-.1667em\lower.7ex\hbox{E}\kern-.125emX}}
\begin{document}

\title{Retrieving Surgical Experience: Video Foundation Models for Similar-Case Robotic Surgical Assistance
}


\author{
    Edoardo Fazzari$^{1,*}$,
    Nicola Messina$^{2}$,
    Alberto Vignola$^{4}$,
    Luca Morgantini$^{3}$,\\
    Fabrizio Falchi$^{2}$,
    Simone Crivellaro$^{3}$,
    and Cesare Stefanini$^{1}$
    \thanks{$^{1}$E. Fazzari and C. Stefanini are with the CMS Division,
    Mohamed bin Zayed University of Artificial Intelligence (MBZUAI),
    Abu Dhabi, UAE.}
    \thanks{$^{2}$N. Messina and F. Falchi are with the Institute of
    Information Science and Technologies (ISTI-CNR), Pisa, Italy.}
    \thanks{$^{3}$L. Morgantini and S. Crivellaro are with the Department
    of Urology, University of Illinois Chicago (UIC), Chicago, IL, USA.}
    \thanks{$^{4}$A. Vignola is with the Department of Urology,
    University of Turin, Turin, Italy.}
    \thanks{$^{*}$Corresponding author:
    edoardo.fazzari@mbzuai.ac.ae.}
}

\maketitle

\begin{abstract}
Video-to-video retrieval in robotic surgery is a challenging yet potentially valuable capability for surgical education, preoperative preparation, and intraoperative decision support. By retrieving relevant segments from previously recorded procedures, surgeons can access reference cases exhibiting similar operative phases, steps, or anatomical situations. However, retrieval from large-scale surgical video archives remains difficult. Existing medical retrieval systems have primarily focused on text-based queries over clinical reports or image-based queries over preoperative imaging, while video-based retrieval remains comparatively underexplored despite video being the primary source of visual information during minimally invasive and robotic procedures.
In this work, we present a training-free framework for efficient robotic surgical video retrieval. Our approach leverages foundation video encoders to extract semantic representations of surgical clips and uses FAISS-based similarity search for efficient nearest-neighbor retrieval, enabling real-time querying without task-specific model training. The framework is integrated into \textbf{SurgiMatch}, a web-based platform that manages surgical videos and their associated feature representations and supports both offline video queries and live-stream-based retrieval.
We evaluate the proposed approach on three datasets: two public surgical video datasets, Cholec80 and MultiByPass140, and a private dataset of robotic urological procedures acquired with the daVinci Single-Port system, including prostatectomy and nephrectomy cases. The results demonstrate that foundation video representations enable meaningful retrieval across different surgical procedures and datasets without task-specific training, highlighting the potential of the proposed framework as a generalizable and real-time solution for surgical video retrieval.

\end{abstract}

\section{Introduction}
Robotic and minimally invasive surgery have transformed modern surgical practice by enabling procedures to be performed with increased precision, improved dexterity, and reduced invasiveness, contributing to improved patient outcomes across a growing range of interventions~\cite{RL2026survey}. Their adoption has steadily increased across surgical specialties and healthcare institutions~\cite{sheetz2020trends}, leading not only to a growing number of procedures but also to the generation of large volumes of intraoperative video data. These recordings are commonly retained for documentation, education, quality assessment, and retrospective analysis of challenging or uncommon cases.

Despite their potential value, surgical video archives remain difficult to exploit effectively~\cite{yu2023live}. As the number and duration of recorded procedures increase, manually searching for a specific operative event, surgical step, or visually similar situation becomes impractical. In contrast to structured clinical reports or preoperative imaging, surgical videos contain long, temporally evolving sequences in which relevant information may be limited to only a short interval within procedures lasting several hours. Consequently, an important challenge is how to efficiently retrieve previously recorded surgical events that are visually and semantically similar to a video segment observed during an ongoing procedure.

Medical information retrieval has been extensively investigated for textual clinical data and static medical imaging, whereas video-to-video retrieval remains comparatively underexplored~\cite{vahistha2026agent}. Surgical video introduces additional challenges due to its high dimensionality, temporal structure, large inter-patient and inter-procedure variability, and the visual similarity that may occur across different stages of an intervention. Nevertheless, the growing volume of recorded procedures creates an opportunity to transform institutional surgical video archives into searchable sources of procedural knowledge. Analogously to content-based image retrieval, a short surgical video segment could be used as a query to identify semantically related segments from previously recorded procedures~\cite{kumar2022hybrid}. Such a capability could be particularly valuable during an ongoing operation. The current surgical video stream could be used to retrieve previously recorded clips depicting similar anatomical configurations, operative steps, or challenging situations, providing surgeons with rapid access to examples of how comparable scenarios appeared or were managed in prior procedures.

Research on surgical activity understanding has mainly focused on temporal recognition and segmentation of surgical phases and steps~\cite{mohamed2026multimodal, elallaf2026medprobclip}. While these approaches provide useful information about procedural workflow, they rely on predefined activity taxonomies and therefore offer limited flexibility for identifying specific anatomical configurations, maneuvers, or intraoperative situations. Surgical video retrieval provides a complementary paradigm, enabling relevant events to be identified directly from their visual content without requiring the video archive to be explicitly organized according to predefined labels. Nevertheless, because of the spatial and temporal complexity of task, only a limited number of works have investigated video-to-video retrieval in this domain.

Early approaches mainly relied on handcrafted representations. \cite{droueche2014computer} investigated retrieval in retinal and cataract surgery using features derived from MPEG-4 compression and Kalman filtering, while \cite{amanat2018video} employed SIFT descriptors and Euclidean-distance matching for meniscal surgery. More recently, \cite{wang2022unsupervised} introduced a self-supervised approach for laparoscopic video retrieval, learning spatial and temporal representations that were combined and binarized into compact hash codes for retrieval using Hamming distance. \cite{yu2023live} similarly trained an I3D-based representation using self-supervised learning and performed retrieval over binarized features stored in a hash-based index. Although effective, these approaches require learning a dedicated representation from the target surgical data before retrieval.

In contrast, we investigate whether recent pretrained video foundation models can be directly employed for surgical video retrieval, without additional training or fine-tuning on the target datasets. This training-free formulation allows the same feature extraction pipeline to be applied across different procedures and datasets without learning a dedicated surgical representation for each setting. The resulting clip embeddings are indexed using FAISS~\cite{douze2025faiss}, a high-performance library for dense-vector similarity search supporting exact and approximate nearest-neighbor retrieval with both CPU and GPU implementations. Vector similarity search is also a key component of modern Retrieval-Augmented Generation (RAG) systems, where embedding-based indices, including FAISS, are used to efficiently retrieve relevant information from large databases. We adopt the same retrieval principle for surgical video, replacing document embeddings with representations of surgical video clips. The complete pipeline is integrated into a web-based platform, named \textit{SurgiMatch}, which manages surgical videos, extracted representations, and retrieval indices. Research on interactive video retrieval systems capable of searching large video archives is continually growing, as demonstrated by video search systems \cite{amato2026visione,jackl2026prak,tran2026nii} participating in major video retrieval challenges \cite{tran2025state,rossetto2025results}, in which medical datasets have also been recently employed \cite{nasirihaghighi2025gynsurg}. Nevertheless, an integrated software designed to directly support the surgeon's work in real surgical operations is still missing. The platform supports both offline clip-based queries and live retrieval from an incoming surgical video stream, allowing the proposed approach to be evaluated in a setting representative of intraoperative use.

In summary, our main contributions are:

\begin{itemize}
    \item We propose a training-free surgical video-to-video retrieval framework combining pretrained video foundation models with FAISS-based similarity search. We further perform an ablation study on the feature extraction and retrieval configurations to identify the most effective setup.

    \item We evaluate the framework on two public laparoscopic surgical datasets, Cholec80Z\cite{twinanda2016endonet} and MultiByPass140~\cite{lavanchy2024challenges}, adapting their phase and step annotations for quantitative retrieval evaluation, and on a private dataset of urological procedures acquired with the daVinci Single-Port system.

    \item We integrate the proposed pipeline into \textit{SurgiMatch}, a web-based platform supporting both offline and live video retrieval, and evaluate its computational performance in an experimental intraoperative retrieval setting.

\end{itemize}

\section{Methods}
\begin{figure*}
    \centering
    \includegraphics[width=0.9\linewidth]{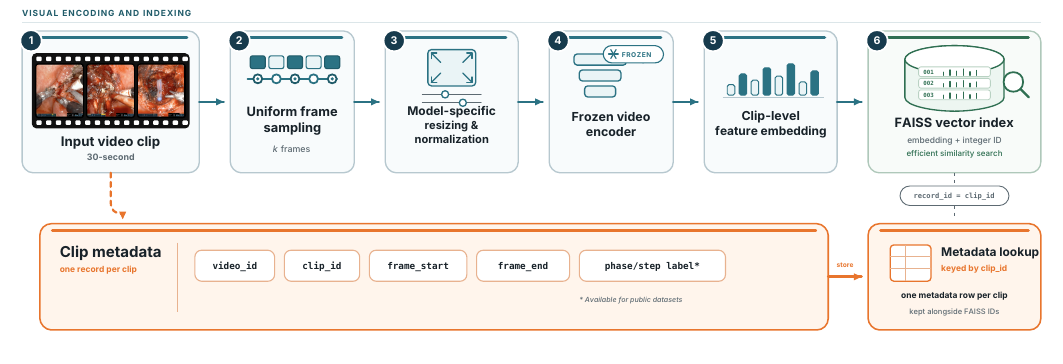}
    \caption{Overview of the video preprocessing and indexing pipeline. Each 30-second clip is uniformly sampled into (k) frames, processed for the target model, encoded by a frozen video encoder, and stored as a clip-level embedding in a FAISS index linked to its metadata.}
    \label{fig:pipeline}
\end{figure*}

We present here the details for our system. An overview of the whole process is shown in \autoref{fig:pipeline}.

\subsection{Datasets and data preparation}
Publicly available robotic and minimally invasive surgical video datasets are generally designed for tasks such as temporal workflow recognition, surgical phase and step segmentation, and tool or anatomy detection and segmentation, rather than video retrieval. Therefore, to enable a quantitative evaluation of our retrieval framework, we follow the protocol proposed in \cite{yu2023live}. Specifically, each surgical video is divided into non-overlapping 30s clips, and each clip is assigned the phase or step label corresponding to its temporal interval. Clips spanning transitions between two or more annotations are discarded to avoid ambiguous labels. We apply this preprocessing strategy to the MultiByPass140 and Cholec80 public datasets.

MultiByPass140~\cite{lavanchy2024challenges} combines the BernByPass70 and StrasByPass70 datasets and contains 140 videos of Roux-en-Y gastric bypass procedures, with 70 procedures from each center. We retain the dataset's predefined splits, using the training and validation videos to construct the retrieval index and the test videos as queries. For phase-based retrieval, comprising 12 phase classes, this preprocessing results in 6,721 indexed clips and 2,938 query clips for BernByPass70, and 10,346 indexed clips and 4,394 query clips for StrasByPass70. For step-based retrieval, comprising 46 step classes, we obtain 5,584 indexed clips and 2,439 query clips for BernByPass70, and 9,132 indexed clips and 3,892 query clips for StrasByPass70.

Cholec80~\cite{twinanda2016endonet} contains 80 videos of laparoscopic cholecystectomy procedures annotated with seven surgical phases. As no official train/test split is defined for our retrieval setting, we use 70 videos to construct the retrieval index and the remaining 10 videos as query cases. After applying the same 30s clip-generation protocol, the resulting dataset contains 4,972 indexed clips and 694 query clips.

In addition to the public datasets, we evaluate our framework on a private robotic surgery dataset, which we refer to as the Prostatectomy-Nephrectomy Single-Port Dataset (PNSPD). PNSPD comprises 11 procedures, corresponding to approximately 37 h of high-resolution 1080p video acquired using the daVinci Single-Port surgical system. The dataset includes both prostatectomy and nephrectomy procedures. Nine videos are used to construct the retrieval index, resulting in 2527 indexed clips. From the remaining two procedures, 10 query clips are manually selected based on clinically salient moments identified by expert surgeons as situations in which retrieving similar content from previous procedures could be useful. These clips are subsequently used to assess the clinical relevance of the retrieved results.

\subsection{Feature extraction}
For feature extraction, we consider three recent foundation models as video encoders: V-JEPA2~\cite{assran2025v}, VideoMAEv2~\cite{wang2023videomae}, and the vision-language model Qwen3-VL-8B~\cite{bai2025qwen3}. Given a surgical video $V$, we divide it into non-overlapping 30-s clips, denoted as $V=\{v_0,\ldots,v_n\}$. For each clip $v_i$, we uniformly sample $k$ frames across its temporal extent and feed them to the corresponding encoder. The number of sampled frames $k$ is selected according to the input configuration of each model. Specifically, we use $k=16$ frames for VideoMAEv2 and $k=64$ frames for V-JEPA2 and Qwen3-VL-8B. Before inference, the sampled frames are processed using the model-specific preprocessing pipeline, including resizing to the expected spatial resolution and applying the transformations and input normalization used during pretraining.

Each clip is represented by a single feature vector $\mathbf{f}_i \in \mathbb{R}^{d}$, where the feature dimensionality $d$ depends on the selected backbone. For VideoMAEv2, we use the clip-level representation directly returned by the encoder. We evaluate both the Base and Large variants, producing feature vectors of dimensionality $d=768$ and $d=1024$, respectively. For V-JEPA2, the encoder produces a set of spatio-temporal token features, which are averaged across the token dimension to obtain a single clip-level representation. We evaluate the Large and Huge variants, resulting in feature dimensions of $d=1024$ and $d=1280$, respectively. For Qwen3-VL-8B, we similarly extract the visual token representations produced by the visual encoder and average them to obtain a single clip-level descriptor of dimensionality $d=4096$.

In our proposed retrieval pipeline, if not otherwise stated, the extracted feature vectors are used directly, without additional dimensionality reduction or $\ell_2$ normalization. We additionally investigate, as part of the ablation study, the effect of applying Principal Component Analysis (PCA, \cite{pearson1901liii}) to V-JEPA2 representations before retrieval.

\subsection{Indexing}
To support efficient nearest-neighbor retrieval, we use FAISS~\cite{douze2025faiss} to index the feature representation of each surgical clip. Given a set of clip descriptors $\{\mathbf{f}_i\}_{i=1}^{N}$ ($N=$ number of indexed clips), each vector is inserted into the FAISS index and associated with metadata identifying the corresponding source video and temporal clip. When available, as for the public datasets, the metadata also includes the surgical phase or step label. These labels are not used during indexing or retrieval, but only for the subsequent evaluation of retrieval performance. For the private dataset, retrieval is therefore performed in the same way without requiring any semantic annotation.

At query time, the feature vector of a query clip is compared against the indexed representations, and the $K$ nearest clips are returned together with their corresponding metadata and similarity scores. Given the scale of the datasets considered in this work, we employ exact nearest-neighbor search, which performs an exhaustive comparison against all indexed vectors. We evaluate two exact FAISS indices: \texttt{IndexFlatL2}, which ranks clips according to squared Euclidean distance, and \texttt{IndexFlatIP}, which ranks them according to inner-product similarity. When using \texttt{IndexFlatIP}, both indexed and query descriptors are $\ell_2$-normalized, making the inner product equivalent to cosine similarity. FAISS additionally supports both CPU- and GPU-based execution, allowing the retrieval pipeline to exploit hardware acceleration when available.

\section{Results \& Discussion}

\subsection{MultiByPass140: Best architecture research and ablation}

MultiByPass140, comprising BernByPass70 and StrasByPass70, was used as the main benchmark for selecting the feature-extraction and retrieval configuration. Its phase and step annotations allow retrieval to be evaluated at three levels of semantic granularity: phase, step, and joint phase--step. We compared five encoder configurations (V-JEPA2 Large and Huge, VideoMAEv2 Base and Large, and Qwen3-VL-8B-Instruct) using the exact FAISS FlatIP and FlatL2 retrieval configurations.

As shown in \autoref{tab:results_bern}, \autoref{tab:results_stras} and \autoref{tab:results_multi}, all pretrained encoders substantially outperform random retrieval. On MultiByPass140, both V-JEPA2 variants achieve a phase P@5 of $0.61$ and an mAP@5 of $0.54$, compared with $0.18$ and $0.11$ for the random baseline. Under both the step and joint phase--step criteria, V-JEPA2 Huge obtains the best results, reaching a P@5 of $0.47$ and an mAP@5 of $0.42$, while V-JEPA2 Large remains close with $0.46$ and $0.40$, respectively. The same overall ranking is observed on BernByPass70 and StrasByPass70, although retrieval performance is consistently higher on StrasByPass70, indicating that center-specific acquisition conditions, workflow characteristics, or data distributions influence retrieval difficulty.

Qwen3-VL-8B-Instruct consistently ranks below V-JEPA2 but above both VideoMAEv2 variants. Interestingly, VideoMAEv2 Base outperforms VideoMAEv2 Large, showing that increasing model capacity does not necessarily improve transfer to surgical retrieval. FlatIP and FlatL2 produce nearly identical results, with differences generally limited to $0.01$. Retrieval quality is therefore primarily determined by the feature representation rather than by the selected exact-search configuration. Overall, V-JEPA2 Huge provides the strongest and most consistent performance and is selected as the reference encoder in combination with FlatL2 for subsequent analyses.

\begin{table}[h!]
    \centering
    \tiny
    \setlength{\tabcolsep}{4pt}
    \setlength{\aboverulesep}{0.05ex}
    \setlength{\belowrulesep}{0.05ex}

    \caption{Ablation analysis over different video encoders on the BernByPass70 dataset. Best results are in bold.}
    \label{tab:results_bern}

    \begin{tabular}{lcccccc}
        \toprule
        \rowcolor{tableheader}
        \textbf{Encoder}
        & \textbf{PCA}
        & \textbf{Similarity}
        & \textbf{P@5}
        & \textbf{mAP@5}
        & \textbf{P@10}
        & \textbf{mAP@10} \\
        \midrule

        \rowcolor{sectionheader}
        \multicolumn{7}{c}{\textbf{BernByPass70 --- Phase}} \\

        \rowcolor{randomrow}
        Random & -- & -- & 0.23 & 0.14 & 0.23 & 0.11 \\
        \midrule

        \IPRow
        & & \texttt{FlatIP} & 0.57 & 0.50 & 0.56 & 0.45 \\

        \LTwoRow
        & \multirow{-2}{*}{--}
        & \texttt{FlatL2} & 0.57 & 0.49 & 0.55 & 0.45 \\
        \cmidrule(lr){2-7}

        \IPRow
        & & \texttt{FlatIP} & 0.56 & 0.47 & 0.52 & 0.41 \\

        \LTwoRow
        & \multirow{-2}{*}{512}
        & \texttt{FlatL2} & 0.56 & 0.47 & 0.52 & 0.41 \\
        \cmidrule(lr){2-7}

        \IPRow
        & & \texttt{FlatIP} & 0.55 & 0.47 & 0.53 & 0.41 \\

        \LTwoRow
        & \multirow{-2}{*}{256}
        & \texttt{FlatL2} & 0.55 & 0.47 & 0.53 & 0.41 \\
        \cmidrule(lr){2-7}

        \IPRow
        & & \texttt{FlatIP} & 0.55 & 0.46 & 0.53 & 0.41 \\

        \LTwoRow
        \multirow{-8}{*}{V-JEPA2 Large}
        & \multirow{-2}{*}{128}
        & \texttt{FlatL2} & 0.55 & 0.47 & 0.53 & 0.41 \\
        \midrule

        \IPRow
        & & \texttt{FlatIP}
        & \textbf{0.58} & \textbf{0.51}
        & \textbf{0.57} & \textbf{0.47} \\

        \LTwoRow
        & \multirow{-2}{*}{--}
        & \texttt{FlatL2}
        & \textbf{0.58} & \textbf{0.51}
        & \textbf{0.57} & \textbf{0.47} \\
        \cmidrule(lr){2-7}

        \IPRow
        & & \texttt{FlatIP} & 0.55 & 0.47 & 0.52 & 0.40 \\

        \LTwoRow
        & \multirow{-2}{*}{512}
        & \texttt{FlatL2} & 0.55 & 0.47 & 0.52 & 0.40 \\
        \cmidrule(lr){2-7}

        \IPRow
        & & \texttt{FlatIP} & 0.56 & 0.47 & 0.53 & 0.42 \\

        \LTwoRow
        & \multirow{-2}{*}{256}
        & \texttt{FlatL2} & 0.56 & 0.47 & 0.53 & 0.42 \\
        \cmidrule(lr){2-7}

        \IPRow
        & & \texttt{FlatIP} & 0.54 & 0.46 & 0.52 & 0.41 \\

        \LTwoRow
        \multirow{-8}{*}{V-JEPA2 Huge}
        & \multirow{-2}{*}{128}
        & \texttt{FlatL2} & 0.54 & 0.46 & 0.52 & 0.41 \\
        \midrule

        \IPRow
        & & \texttt{FlatIP} & 0.52 & 0.44 & 0.51 & 0.40 \\

        \LTwoRow
        \multirow{-2}{*}{VideoMAE-V2-Base}
        & \multirow{-2}{*}{--}
        & \texttt{FlatL2} & 0.52 & 0.44 & 0.51 & 0.41 \\
        \midrule

        \IPRow
        & & \texttt{FlatIP} & 0.48 & 0.39 & 0.47 & 0.35 \\

        \LTwoRow
        \multirow{-2}{*}{VideoMAE-V2-Large}
        & \multirow{-2}{*}{--}
        & \texttt{FlatL2} & 0.48 & 0.39 & 0.47 & 0.35 \\
        \midrule

        \IPRow
        & & \texttt{FlatIP} & 0.55 & 0.46 & 0.53 & 0.42 \\

        \LTwoRow
        \multirow{-2}{*}{Qwen-3-VL-Instruct}
        & \multirow{-2}{*}{--}
        & \texttt{FlatL2} & 0.55 & 0.46 & 0.53 & 0.42 \\
        \midrule

        \IPRow
        & & \texttt{FlatIP} & 0.50 & 0.42 & 0.48 & 0.38 \\

        \LTwoRow
        \multirow{-2}{*}{Qwen-3-VL-Instruct + Text}
        & \multirow{-2}{*}{--}
        & \texttt{FlatL2} & 0.50 & 0.42 & 0.48 & 0.38 \\
        \midrule

        \rowcolor{sectionheader}
        \multicolumn{7}{c}{\textbf{BernByPass70 --- Step}} \\

        \rowcolor{randomrow}
        Random & -- & -- & 0.10 & 0.06 & 0.10 & 0.04 \\
        \midrule

        \IPRow
        & & \texttt{FlatIP}
        & \textbf{0.41} & 0.35 & 0.39 & \textbf{0.32} \\

        \LTwoRow
        & \multirow{-2}{*}{--}
        & \texttt{FlatL2}
        & \textbf{0.41} & 0.35 & 0.39 & \textbf{0.32} \\
        \cmidrule(lr){2-7}

        \IPRow
        & & \texttt{FlatIP} & 0.39 & 0.32 & 0.36 & 0.26 \\

        \LTwoRow
        & \multirow{-2}{*}{512}
        & \texttt{FlatL2} & 0.39 & 0.32 & 0.36 & 0.26 \\
        \cmidrule(lr){2-7}

        \IPRow
        & & \texttt{FlatIP} & 0.39 & 0.32 & 0.36 & 0.27 \\

        \LTwoRow
        & \multirow{-2}{*}{256}
        & \texttt{FlatL2} & 0.39 & 0.32 & 0.36 & 0.27 \\
        \cmidrule(lr){2-7}

        \IPRow
        & & \texttt{FlatIP} & 0.38 & 0.31 & 0.36 & 0.26 \\

        \LTwoRow
        \multirow{-8}{*}{V-JEPA2 Large}
        & \multirow{-2}{*}{128}
        & \texttt{FlatL2} & 0.38 & 0.31 & 0.36 & 0.26 \\
        \midrule

        \IPRow
        & & \texttt{FlatIP}
        & \textbf{0.41} & \textbf{0.36}
        & \textbf{0.40} & \textbf{0.32} \\

        \LTwoRow
        & \multirow{-2}{*}{--}
        & \texttt{FlatL2}
        & \textbf{0.41} & \textbf{0.36}
        & \textbf{0.40} & \textbf{0.32} \\
        \cmidrule(lr){2-7}

        \IPRow
        & & \texttt{FlatIP} & 0.38 & 0.31 & 0.36 & 0.26 \\

        \LTwoRow
        & \multirow{-2}{*}{512}
        & \texttt{FlatL2} & 0.38 & 0.31 & 0.36 & 0.26 \\
        \cmidrule(lr){2-7}

        \IPRow
        & & \texttt{FlatIP} & 0.40 & 0.33 & 0.37 & 0.28 \\

        \LTwoRow
        & \multirow{-2}{*}{256}
        & \texttt{FlatL2} & 0.40 & 0.33 & 0.37 & 0.28 \\
        \cmidrule(lr){2-7}

        \IPRow
        & & \texttt{FlatIP} & 0.39 & 0.32 & 0.36 & 0.27 \\

        \LTwoRow
        \multirow{-8}{*}{V-JEPA2 Huge}
        & \multirow{-2}{*}{128}
        & \texttt{FlatL2} & 0.39 & 0.32 & 0.36 & 0.27 \\
        \midrule

        \IPRow
        & & \texttt{FlatIP} & 0.36 & 0.30 & 0.34 & 0.27 \\

        \LTwoRow
        \multirow{-2}{*}{VideoMAE-V2-Base}
        & \multirow{-2}{*}{--}
        & \texttt{FlatL2} & 0.36 & 0.30 & 0.34 & 0.27 \\
        \midrule

        \IPRow
        & & \texttt{FlatIP} & 0.32 & 0.25 & 0.31 & 0.22 \\

        \LTwoRow
        \multirow{-2}{*}{VideoMAE-V2-Large}
        & \multirow{-2}{*}{--}
        & \texttt{FlatL2} & 0.32 & 0.25 & 0.31 & 0.22 \\
        \midrule

        \IPRow
        & & \texttt{FlatIP} & 0.38 & 0.32 & 0.37 & 0.30 \\

        \LTwoRow
        \multirow{-2}{*}{Qwen-3-VL-Instruct}
        & \multirow{-2}{*}{--}
        & \texttt{FlatL2} & 0.38 & 0.32 & 0.37 & 0.30 \\
        \midrule

        \IPRow
        & & \texttt{FlatIP} & 0.35 & 0.29 & 0.34 & 0.27 \\

        \LTwoRow
        \multirow{-2}{*}{Qwen-3-VL-Instruct + Text}
        & \multirow{-2}{*}{--}
        & \texttt{FlatL2} & 0.35 & 0.29 & 0.34 & 0.27 \\
        \midrule

        \rowcolor{sectionheader}
        \multicolumn{7}{c}{\textbf{BernByPass70 --- Joint Phase + Step}} \\

        \rowcolor{randomrow}
        Random & -- & -- & 0.11 & 0.06 & 0.11 & 0.05 \\
        \midrule

        \IPRow
        & & \texttt{FlatIP}
        & 0.42 & 0.36 & 0.40 & \textbf{0.33} \\

        \LTwoRow
        & \multirow{-2}{*}{--}
        & \texttt{FlatL2}
        & 0.42 & 0.36 & 0.40 & \textbf{0.33} \\
        \cmidrule(lr){2-7}

        \IPRow
        & & \texttt{FlatIP} & 0.40 & 0.33 & 0.37 & 0.27 \\

        \LTwoRow
        & \multirow{-2}{*}{512}
        & \texttt{FlatL2} & 0.07 & 0.06 & 0.05 & 0.03 \\
        \cmidrule(lr){2-7}

        \IPRow
        & & \texttt{FlatIP} & 0.40 & 0.32 & 0.37 & 0.28 \\

        \LTwoRow
        & \multirow{-2}{*}{256}
        & \texttt{FlatL2} & 0.36 & 0.30 & 0.33 & 0.26 \\
        \cmidrule(lr){2-7}

        \IPRow
        & & \texttt{FlatIP} & 0.39 & 0.32 & 0.37 & 0.27 \\

        \LTwoRow
        \multirow{-8}{*}{V-JEPA2 Large}
        & \multirow{-2}{*}{128}
        & \texttt{FlatL2} & 0.39 & 0.33 & 0.36 & 0.28 \\
        \midrule

        \IPRow
        & & \texttt{FlatIP}
        & \textbf{0.43} & \textbf{0.37}
        & \textbf{0.41} & \textbf{0.33} \\

        \LTwoRow
        & \multirow{-2}{*}{--}
        & \texttt{FlatL2}
        & 0.42 & \textbf{0.37}
        & \textbf{0.41} & \textbf{0.33} \\
        \cmidrule(lr){2-7}

        \IPRow
        & & \texttt{FlatIP} & 0.39 & 0.32 & 0.36 & 0.27 \\

        \LTwoRow
        & \multirow{-2}{*}{512}
        & \texttt{FlatL2} & 0.04 & 0.03 & 0.03 & 0.02 \\
        \cmidrule(lr){2-7}

        \IPRow
        & & \texttt{FlatIP} & 0.41 & 0.33 & 0.38 & 0.29 \\

        \LTwoRow
        & \multirow{-2}{*}{256}
        & \texttt{FlatL2} & 0.36 & 0.31 & 0.34 & 0.27 \\
        \cmidrule(lr){2-7}

        \IPRow
        & & \texttt{FlatIP} & 0.39 & 0.33 & 0.37 & 0.28 \\

        \LTwoRow
        \multirow{-8}{*}{V-JEPA2 Huge}
        & \multirow{-2}{*}{128}
        & \texttt{FlatL2} & 0.37 & 0.31 & 0.35 & 0.27 \\
        \midrule

        \IPRow
        & & \texttt{FlatIP} & 0.37 & 0.31 & 0.36 & 0.28 \\

        \LTwoRow
        \multirow{-2}{*}{VideoMAE-V2-Base}
        & \multirow{-2}{*}{--}
        & \texttt{FlatL2} & 0.37 & 0.31 & 0.35 & 0.28 \\
        \midrule

        \IPRow
        & & \texttt{FlatIP} & 0.33 & 0.26 & 0.32 & 0.23 \\

        \LTwoRow
        \multirow{-2}{*}{VideoMAE-V2-Large}
        & \multirow{-2}{*}{--}
        & \texttt{FlatL2} & 0.33 & 0.26 & 0.32 & 0.23 \\
        \midrule

        \IPRow
        & & \texttt{FlatIP} & 0.39 & 0.33 & 0.38 & 0.31 \\

        \LTwoRow
        \multirow{-2}{*}{Qwen-3-VL-Instruct}
        & \multirow{-2}{*}{--}
        & \texttt{FlatL2} & 0.39 & 0.33 & 0.38 & 0.31 \\
        \midrule

        \IPRow
        & & \texttt{FlatIP} & 0.36 & 0.30 & 0.35 & 0.27 \\

        \LTwoRow
        \multirow{-2}{*}{Qwen-3-VL-Instruct + Text}
        & \multirow{-2}{*}{--}
        & \texttt{FlatL2} & 0.36 & 0.30 & 0.35 & 0.27 \\
        \bottomrule
    \end{tabular}
\end{table}

\begin{table}[h!]
    \centering
    \tiny
    \setlength{\tabcolsep}{4pt}
    \setlength{\aboverulesep}{0.05ex}
    \setlength{\belowrulesep}{0.05ex}

    \caption{Ablation analysis over different video encoders on the StrasByPass70 dataset. Best results are in bold.}
    \label{tab:results_stras}

    \begin{tabular}{lcccccc}
        \toprule
        \rowcolor{tableheader}
        \textbf{Encoder}
        & \textbf{PCA}
        & \textbf{Similarity}
        & \textbf{P@5}
        & \textbf{mAP@5}
        & \textbf{P@10}
        & \textbf{mAP@10} \\
        \midrule

        \rowcolor{sectionheader}
        \multicolumn{7}{c}{\textbf{StrasByPass70 --- Phase}} \\

        \rowcolor{randomrow}
        Random & -- & -- & 0.16 & 0.09 & 0.16 & 0.07 \\
        \midrule

        \multirow{8}{*}{V-JEPA2 Large}
        & \multirow{2}{*}{--}
        & \texttt{FlatIP} & 0.63 & \textbf{0.57} & \textbf{0.61} & \textbf{0.52} \\
        & & \texttt{FlatL2} & 0.63 & 0.56 & \textbf{0.61} & \textbf{0.52} \\
        \cmidrule(lr){2-7}

        & \multirow{2}{*}{512}
        & \texttt{FlatIP} & \textbf{0.64} & 0.56 & 0.60 & 0.50 \\
        & & \texttt{FlatL2} & \textbf{0.64} & 0.56 & 0.60 & 0.50 \\
        \cmidrule(lr){2-7}

        & \multirow{2}{*}{256}
        & \texttt{FlatIP} & 0.63 & 0.56 & 0.60 & 0.49 \\
        & & \texttt{FlatL2} & 0.63 & 0.56 & 0.60 & 0.49 \\
        \cmidrule(lr){2-7}

        & \multirow{2}{*}{128}
        & \texttt{FlatIP} & 0.62 & 0.54 & 0.59 & 0.48 \\
        & & \texttt{FlatL2} & 0.62 & 0.54 & 0.59 & 0.48 \\
        \midrule

        \multirow{8}{*}{V-JEPA2 Huge}
        & \multirow{2}{*}{--}
        & \texttt{FlatIP} & 0.63 & \textbf{0.57} & \textbf{0.61} & 0.51 \\
        & & \texttt{FlatL2} & 0.63 & \textbf{0.57} & \textbf{0.61} & 0.51 \\
        \cmidrule(lr){2-7}

        & \multirow{2}{*}{512}
        & \texttt{FlatIP} & 0.63 & 0.55 & 0.58 & 0.48 \\
        & & \texttt{FlatL2} & \textbf{0.64} & 0.56 & 0.60 & 0.50 \\
        \cmidrule(lr){2-7}

        & \multirow{2}{*}{256}
        & \texttt{FlatIP} & 0.63 & 0.55 & 0.59 & 0.49 \\
        & & \texttt{FlatL2} & 0.63 & 0.56 & 0.60 & 0.49 \\
        \cmidrule(lr){2-7}

        & \multirow{2}{*}{128}
        & \texttt{FlatIP} & 0.61 & 0.53 & 0.58 & 0.47 \\
        & & \texttt{FlatL2} & 0.62 & 0.54 & 0.59 & 0.48 \\
        \midrule

        \multirow{2}{*}{VideoMAE-V2-Base}
        & \multirow{2}{*}{--}
        & \texttt{FlatIP} & 0.54 & 0.45 & 0.52 & 0.41 \\
        & & \texttt{FlatL2} & 0.54 & 0.45 & 0.52 & 0.41 \\
        \midrule

        \multirow{2}{*}{VideoMAE-V2-Large}
        & \multirow{2}{*}{--}
        & \texttt{FlatIP} & 0.51 & 0.43 & 0.49 & 0.38 \\
        & & \texttt{FlatL2} & 0.51 & 0.42 & 0.49 & 0.38 \\
        \midrule

        \multirow{2}{*}{Qwen-3-VL-Instruct}
        & \multirow{2}{*}{--}
        & \texttt{FlatIP} & 0.59 & 0.51 & 0.57 & 0.47 \\
        & & \texttt{FlatL2} & 0.59 & 0.51 & 0.57 & 0.46 \\
        \midrule

        \multirow{2}{*}{Qwen-3-VL-Instruct + Text}
        & \multirow{2}{*}{--}
        & \texttt{FlatIP} & 0.48 & 0.39 & 0.46 & 0.35 \\
        & & \texttt{FlatL2} & 0.48 & 0.39 & 0.46 & 0.34 \\
        \midrule

        \rowcolor{sectionheader}
        \multicolumn{7}{c}{\textbf{StrasByPass70 --- Step}} \\

        \rowcolor{randomrow}
        Random & -- & -- & 0.07 & 0.04 & 0.07 & 0.03 \\
        \midrule

        \multirow{8}{*}{V-JEPA2 Large}
        & \multirow{2}{*}{--}
        & \texttt{FlatIP} & 0.50 & 0.44 & 0.47 & 0.39 \\
        & & \texttt{FlatL2} & 0.50 & 0.44 & 0.47 & 0.39 \\
        \cmidrule(lr){2-7}

        & \multirow{2}{*}{512}
        & \texttt{FlatIP} & \textbf{0.51} & 0.44 & 0.47 & 0.38 \\
        & & \texttt{FlatL2} & \textbf{0.51} & 0.44 & 0.47 & 0.38 \\
        \cmidrule(lr){2-7}

        & \multirow{2}{*}{256}
        & \texttt{FlatIP} & \textbf{0.51} & 0.44 & 0.47 & 0.37 \\
        & & \texttt{FlatL2} & \textbf{0.51} & 0.44 & 0.47 & 0.37 \\
        \cmidrule(lr){2-7}

        & \multirow{2}{*}{128}
        & \texttt{FlatIP} & 0.49 & 0.42 & 0.46 & 0.37 \\
        & & \texttt{FlatL2} & 0.49 & 0.42 & 0.46 & 0.37 \\
        \midrule

        \multirow{8}{*}{V-JEPA2 Huge}
        & \multirow{2}{*}{--}
        & \texttt{FlatIP}
        & \textbf{0.51} & \textbf{0.45}
        & \textbf{0.48} & \textbf{0.40} \\
        & & \texttt{FlatL2}
        & \textbf{0.51} & \textbf{0.45}
        & \textbf{0.48} & \textbf{0.40} \\
        \cmidrule(lr){2-7}

        & \multirow{2}{*}{512}
        & \texttt{FlatIP} & \textbf{0.51} & 0.44 & 0.46 & 0.37 \\
        & & \texttt{FlatL2} & \textbf{0.51} & 0.44 & 0.47 & 0.38 \\
        \cmidrule(lr){2-7}

        & \multirow{2}{*}{256}
        & \texttt{FlatIP} & \textbf{0.51} & 0.44 & 0.47 & 0.38 \\
        & & \texttt{FlatL2} & \textbf{0.51} & 0.44 & 0.47 & 0.37 \\
        \cmidrule(lr){2-7}

        & \multirow{2}{*}{128}
        & \texttt{FlatIP} & 0.49 & 0.42 & 0.46 & 0.36 \\
        & & \texttt{FlatL2} & 0.49 & 0.42 & 0.46 & 0.37 \\
        \midrule

        \multirow{2}{*}{VideoMAE-V2-Base}
        & \multirow{2}{*}{--}
        & \texttt{FlatIP} & 0.40 & 0.32 & 0.38 & 0.28 \\
        & & \texttt{FlatL2} & 0.40 & 0.32 & 0.38 & 0.28 \\
        \midrule

        \multirow{2}{*}{VideoMAE-V2-Large}
        & \multirow{2}{*}{--}
        & \texttt{FlatIP} & 0.39 & 0.32 & 0.37 & 0.28 \\
        & & \texttt{FlatL2} & 0.39 & 0.32 & 0.37 & 0.28 \\
        \midrule

        \multirow{2}{*}{Qwen-3-VL-Instruct}
        & \multirow{2}{*}{--}
        & \texttt{FlatIP} & 0.46 & 0.39 & 0.44 & 0.35 \\
        & & \texttt{FlatL2} & 0.46 & 0.39 & 0.44 & 0.35 \\
        \midrule

        \multirow{2}{*}{Qwen-3-VL-Instruct + Text}
        & \multirow{2}{*}{--}
        & \texttt{FlatIP} & 0.35 & 0.28 & 0.33 & 0.24 \\
        & & \texttt{FlatL2} & 0.35 & 0.28 & 0.33 & 0.24 \\
        \midrule

        \rowcolor{sectionheader}
        \multicolumn{7}{c}{\textbf{StrasByPass70 --- Joint Phase + Step}} \\

        \rowcolor{randomrow}
        Random & -- & -- & 0.07 & 0.04 & 0.07 & 0.03 \\
        \midrule

        \multirow{8}{*}{V-JEPA2 Large}
        & \multirow{2}{*}{--}
        & \texttt{FlatIP} & 0.50 & 0.44 & 0.47 & 0.39 \\
        & & \texttt{FlatL2} & 0.50 & 0.44 & 0.47 & 0.39 \\
        \cmidrule(lr){2-7}

        & \multirow{2}{*}{512}
        & \texttt{FlatIP} & \textbf{0.51} & 0.44 & 0.47 & 0.37 \\
        & & \texttt{FlatL2} & 0.31 & 0.26 & 0.23 & 0.18 \\
        \cmidrule(lr){2-7}

        & \multirow{2}{*}{256}
        & \texttt{FlatIP} & \textbf{0.51} & 0.44 & 0.47 & 0.37 \\
        & & \texttt{FlatL2} & 0.39 & 0.32 & 0.35 & 0.26 \\
        \cmidrule(lr){2-7}

        & \multirow{2}{*}{128}
        & \texttt{FlatIP} & 0.49 & 0.42 & 0.46 & 0.37 \\
        & & \texttt{FlatL2} & 0.44 & 0.37 & 0.40 & 0.31 \\
        \midrule

        \multirow{8}{*}{V-JEPA2 Huge}
        & \multirow{2}{*}{--}
        & \texttt{FlatIP}
        & \textbf{0.51} & \textbf{0.45}
        & \textbf{0.48} & \textbf{0.40} \\
        & & \texttt{FlatL2}
        & \textbf{0.51} & \textbf{0.45}
        & \textbf{0.48} & \textbf{0.40} \\
        \cmidrule(lr){2-7}

        & \multirow{2}{*}{512}
        & \texttt{FlatIP} & \textbf{0.51} & 0.44 & 0.46 & 0.37 \\
        & & \texttt{FlatL2} & 0.25 & 0.21 & 0.15 & 0.12 \\
        \cmidrule(lr){2-7}

        & \multirow{2}{*}{256}
        & \texttt{FlatIP} & \textbf{0.51} & 0.44 & 0.47 & 0.38 \\
        & & \texttt{FlatL2} & 0.39 & 0.32 & 0.35 & 0.26 \\
        \cmidrule(lr){2-7}

        & \multirow{2}{*}{128}
        & \texttt{FlatIP} & 0.49 & 0.42 & 0.46 & 0.36 \\
        & & \texttt{FlatL2} & 0.44 & 0.37 & 0.40 & 0.31 \\
        \midrule

        \multirow{2}{*}{VideoMAE-V2-Base}
        & \multirow{2}{*}{--}
        & \texttt{FlatIP} & 0.40 & 0.32 & 0.38 & 0.28 \\
        & & \texttt{FlatL2} & 0.39 & 0.32 & 0.37 & 0.27 \\
        \midrule

        \multirow{2}{*}{VideoMAE-V2-Large}
        & \multirow{2}{*}{--}
        & \texttt{FlatIP} & 0.39 & 0.32 & 0.37 & 0.28 \\
        & & \texttt{FlatL2} & 0.39 & 0.32 & 0.37 & 0.28 \\
        \midrule

        \multirow{2}{*}{Qwen-3-VL-Instruct}
        & \multirow{2}{*}{--}
        & \texttt{FlatIP} & 0.46 & 0.39 & 0.44 & 0.35 \\
        & & \texttt{FlatL2} & 0.46 & 0.39 & 0.43 & 0.34 \\
        \midrule

        \multirow{2}{*}{Qwen-3-VL-Instruct + Text}
        & \multirow{2}{*}{--}
        & \texttt{FlatIP} & 0.35 & 0.28 & 0.33 & 0.24 \\
        & & \texttt{FlatL2} & 0.35 & 0.28 & 0.33 & 0.24 \\
        \bottomrule
    \end{tabular}
\end{table}

\begin{table}[h!]
    \centering
    \tiny
    \setlength{\tabcolsep}{4pt}
    \setlength{\aboverulesep}{0.05ex}
    \setlength{\belowrulesep}{0.05ex}

    \caption{Ablation analysis over different video encoders on the MultiByPass140 dataset. Best results are in bold.}
    \label{tab:results_multi}

    \begin{tabular}{lcccccc}
        \toprule
        \rowcolor{tableheader}
        \textbf{Encoder}
        & \textbf{PCA}
        & \textbf{Similarity}
        & \textbf{P@5}
        & \textbf{mAP@5}
        & \textbf{P@10}
        & \textbf{mAP@10} \\
        \midrule

        \rowcolor{sectionheader}
        \multicolumn{7}{c}{\textbf{MultiByPass140 --- Phase}} \\

        \rowcolor{randomrow}
        Random & -- & -- & 0.18 & 0.11 & 0.18 & 0.08 \\
        \midrule

        \multirow{8}{*}{V-JEPA2 Large}
        & \multirow{2}{*}{--}
        & \texttt{FlatIP}
        & \textbf{0.61} & \textbf{0.54}
        & \textbf{0.59} & \textbf{0.49} \\
        & & \texttt{FlatL2}
        & \textbf{0.61} & \textbf{0.54}
        & \textbf{0.59} & \textbf{0.49} \\
        \cmidrule(lr){2-7}

        & \multirow{2}{*}{512}
        & \texttt{FlatIP} & 0.59 & 0.51 & 0.55 & 0.44 \\
        & & \texttt{FlatL2} & 0.59 & 0.51 & 0.55 & 0.44 \\
        \cmidrule(lr){2-7}

        & \multirow{2}{*}{256}
        & \texttt{FlatIP} & 0.59 & 0.51 & 0.55 & 0.44 \\
        & & \texttt{FlatL2} & 0.59 & 0.51 & 0.55 & 0.44 \\
        \cmidrule(lr){2-7}

        & \multirow{2}{*}{128}
        & \texttt{FlatIP} & 0.57 & 0.49 & 0.53 & 0.43 \\
        & & \texttt{FlatL2} & 0.57 & 0.49 & 0.53 & 0.43 \\
        \midrule

        \multirow{8}{*}{V-JEPA2 Huge}
        & \multirow{2}{*}{--}
        & \texttt{FlatIP}
        & \textbf{0.61} & \textbf{0.54}
        & \textbf{0.59} & \textbf{0.49} \\
        & & \texttt{FlatL2}
        & \textbf{0.61} & \textbf{0.54}
        & \textbf{0.59} & \textbf{0.49} \\
        \cmidrule(lr){2-7}

        & \multirow{2}{*}{512}
        & \texttt{FlatIP} & 0.58 & 0.50 & 0.53 & 0.43 \\
        & & \texttt{FlatL2} & 0.58 & 0.50 & 0.53 & 0.43 \\
        \cmidrule(lr){2-7}

        & \multirow{2}{*}{256}
        & \texttt{FlatIP} & 0.58 & 0.50 & 0.54 & 0.43 \\
        & & \texttt{FlatL2} & 0.58 & 0.50 & 0.54 & 0.43 \\
        \cmidrule(lr){2-7}

        & \multirow{2}{*}{128}
        & \texttt{FlatIP} & 0.56 & 0.47 & 0.53 & 0.41 \\
        & & \texttt{FlatL2} & 0.56 & 0.47 & 0.53 & 0.41 \\
        \midrule

        \multirow{2}{*}{VideoMAE-V2-Base}
        & \multirow{2}{*}{--}
        & \texttt{FlatIP} & 0.53 & 0.44 & 0.51 & 0.40 \\
        & & \texttt{FlatL2} & 0.53 & 0.44 & 0.51 & 0.40 \\
        \midrule

        \multirow{2}{*}{VideoMAE-V2-Large}
        & \multirow{2}{*}{--}
        & \texttt{FlatIP} & 0.49 & 0.40 & 0.47 & 0.36 \\
        & & \texttt{FlatL2} & 0.49 & 0.40 & 0.47 & 0.36 \\
        \midrule

        \multirow{2}{*}{Qwen-3-VL-Instruct}
        & \multirow{2}{*}{--}
        & \texttt{FlatIP} & 0.57 & 0.49 & 0.55 & 0.45 \\
        & & \texttt{FlatL2} & 0.57 & 0.49 & 0.55 & 0.45 \\
        \midrule

        \multirow{2}{*}{Qwen-3-VL-Instruct + Text}
        & \multirow{2}{*}{--}
        & \texttt{FlatIP} & 0.48 & 0.40 & 0.46 & 0.36 \\
        & & \texttt{FlatL2} & 0.48 & 0.40 & 0.46 & 0.35 \\
        \midrule

        \rowcolor{sectionheader}
        \multicolumn{7}{c}{\textbf{MultiByPass140 --- Step}} \\

        \rowcolor{randomrow}
        Random & -- & -- & 0.08 & 0.04 & 0.08 & 0.03 \\
        \midrule

        \multirow{8}{*}{V-JEPA2 Large}
        & \multirow{2}{*}{--}
        & \texttt{FlatIP} & 0.46 & 0.40 & 0.44 & 0.36 \\
        & & \texttt{FlatL2} & 0.46 & 0.40 & 0.44 & 0.36 \\
        \cmidrule(lr){2-7}

        & \multirow{2}{*}{512}
        & \texttt{FlatIP} & 0.45 & 0.38 & 0.41 & 0.32 \\
        & & \texttt{FlatL2} & 0.06 & 0.06 & 0.04 & 0.03 \\
        \cmidrule(lr){2-7}

        & \multirow{2}{*}{256}
        & \texttt{FlatIP} & 0.45 & 0.38 & 0.41 & 0.32 \\
        & & \texttt{FlatL2} & 0.34 & 0.28 & 0.30 & 0.23 \\
        \cmidrule(lr){2-7}

        & \multirow{2}{*}{128}
        & \texttt{FlatIP} & 0.43 & 0.36 & 0.40 & 0.30 \\
        & & \texttt{FlatL2} & 0.38 & 0.32 & 0.35 & 0.26 \\
        \midrule

        \multirow{8}{*}{V-JEPA2 Huge}
        & \multirow{2}{*}{--}
        & \texttt{FlatIP}
        & \textbf{0.47} & \textbf{0.42}
        & \textbf{0.45} & \textbf{0.37} \\
        & & \texttt{FlatL2}
        & \textbf{0.47} & 0.41
        & \textbf{0.45} & \textbf{0.37} \\
        \cmidrule(lr){2-7}

        & \multirow{2}{*}{512}
        & \texttt{FlatIP} & 0.45 & 0.38 & 0.40 & 0.31 \\
        & & \texttt{FlatL2} & 0.04 & 0.04 & 0.03 & 0.02 \\
        \cmidrule(lr){2-7}

        & \multirow{2}{*}{256}
        & \texttt{FlatIP} & 0.45 & 0.38 & 0.41 & 0.31 \\
        & & \texttt{FlatL2} & 0.33 & 0.27 & 0.30 & 0.23 \\
        \cmidrule(lr){2-7}

        & \multirow{2}{*}{128}
        & \texttt{FlatIP} & 0.43 & 0.36 & 0.39 & 0.30 \\
        & & \texttt{FlatL2} & 0.37 & 0.31 & 0.34 & 0.25 \\
        \midrule

        \multirow{2}{*}{VideoMAE-V2-Base}
        & \multirow{2}{*}{--}
        & \texttt{FlatIP} & 0.38 & 0.31 & 0.36 & 0.27 \\
        & & \texttt{FlatL2} & 0.38 & 0.31 & 0.36 & 0.27 \\
        \midrule

        \multirow{2}{*}{VideoMAE-V2-Large}
        & \multirow{2}{*}{--}
        & \texttt{FlatIP} & 0.35 & 0.28 & 0.34 & 0.25 \\
        & & \texttt{FlatL2} & 0.35 & 0.28 & 0.34 & 0.25 \\
        \midrule

        \multirow{2}{*}{Qwen-3-VL-Instruct}
        & \multirow{2}{*}{--}
        & \texttt{FlatIP} & 0.43 & 0.37 & 0.41 & 0.33 \\
        & & \texttt{FlatL2} & 0.43 & 0.37 & 0.41 & 0.33 \\
        \midrule

        \multirow{2}{*}{Qwen-3-VL-Instruct + Text}
        & \multirow{2}{*}{--}
        & \texttt{FlatIP} & 0.35 & 0.28 & 0.33 & 0.25 \\
        & & \texttt{FlatL2} & 0.35 & 0.28 & 0.33 & 0.25 \\
        \midrule

        \rowcolor{sectionheader}
        \multicolumn{7}{c}{\textbf{MultiByPass140 --- Joint Phase + Step}} \\

        \rowcolor{randomrow}
        Random & -- & -- & 0.08 & 0.04 & 0.08 & 0.03 \\
        \midrule

        \multirow{8}{*}{V-JEPA2 Large}
        & \multirow{2}{*}{--}
        & \texttt{FlatIP} & 0.46 & 0.40 & 0.44 & 0.36 \\
        & & \texttt{FlatL2} & 0.46 & 0.40 & 0.44 & 0.36 \\
        \cmidrule(lr){2-7}

        & \multirow{2}{*}{512}
        & \texttt{FlatIP} & 0.45 & 0.38 & 0.41 & 0.32 \\
        & & \texttt{FlatL2} & 0.06 & 0.06 & 0.04 & 0.03 \\
        \cmidrule(lr){2-7}

        & \multirow{2}{*}{256}
        & \texttt{FlatIP} & 0.45 & 0.38 & 0.41 & 0.32 \\
        & & \texttt{FlatL2} & 0.34 & 0.28 & 0.30 & 0.23 \\
        \cmidrule(lr){2-7}

        & \multirow{2}{*}{128}
        & \texttt{FlatIP} & 0.43 & 0.36 & 0.40 & 0.30 \\
        & & \texttt{FlatL2} & 0.38 & 0.32 & 0.35 & 0.26 \\
        \midrule

        \multirow{8}{*}{V-JEPA2 Huge}
        & \multirow{2}{*}{--}
        & \texttt{FlatIP}
        & \textbf{0.47} & \textbf{0.42}
        & \textbf{0.45} & \textbf{0.37} \\
        & & \texttt{FlatL2}
        & \textbf{0.47} & 0.41
        & \textbf{0.45} & \textbf{0.37} \\
        \cmidrule(lr){2-7}

        & \multirow{2}{*}{512}
        & \texttt{FlatIP} & 0.45 & 0.38 & 0.40 & 0.31 \\
        & & \texttt{FlatL2} & 0.04 & 0.04 & 0.03 & 0.02 \\
        \cmidrule(lr){2-7}

        & \multirow{2}{*}{256}
        & \texttt{FlatIP} & 0.45 & 0.38 & 0.41 & 0.31 \\
        & & \texttt{FlatL2} & 0.33 & 0.27 & 0.30 & 0.23 \\
        \cmidrule(lr){2-7}

        & \multirow{2}{*}{128}
        & \texttt{FlatIP} & 0.43 & 0.36 & 0.39 & 0.30 \\
        & & \texttt{FlatL2} & 0.37 & 0.31 & 0.34 & 0.25 \\
        \midrule

        \multirow{2}{*}{VideoMAE-V2-Base}
        & \multirow{2}{*}{--}
        & \texttt{FlatIP} & 0.38 & 0.31 & 0.36 & 0.27 \\
        & & \texttt{FlatL2} & 0.38 & 0.31 & 0.36 & 0.27 \\
        \midrule

        \multirow{2}{*}{VideoMAE-V2-Large}
        & \multirow{2}{*}{--}
        & \texttt{FlatIP} & 0.35 & 0.28 & 0.34 & 0.25 \\
        & & \texttt{FlatL2} & 0.35 & 0.28 & 0.34 & 0.25 \\
        \midrule

        \multirow{2}{*}{Qwen-3-VL-Instruct}
        & \multirow{2}{*}{--}
        & \texttt{FlatIP} & 0.43 & 0.37 & 0.41 & 0.33 \\
        & & \texttt{FlatL2} & 0.43 & 0.37 & 0.41 & 0.33 \\
        \midrule

        \multirow{2}{*}{Qwen-3-VL-Instruct + Text}
        & \multirow{2}{*}{--}
        & \texttt{FlatIP} & 0.35 & 0.28 & 0.33 & 0.25 \\
        & & \texttt{FlatL2} & 0.35 & 0.28 & 0.33 & 0.25 \\
        \bottomrule
    \end{tabular}
\end{table}

\subsubsection{Feature reduction analysis}
We investigated whether the dimensionality of the V-JEPA2 feature representations could be reduced using Principal Component Analysis (PCA). The original embeddings were projected to 512, 256, and 128 dimensions, with the complete results reported in \autoref{tab:results_bern}, \ref{tab:results_stras} and \ref{tab:results_multi}. Across all evaluated settings, retrieval performance progressively decreased as the feature dimensionality was reduced.
Given that retrieval latency for the current dataset sizes is already in the order of microseconds, dimensionality reduction does not provide a meaningful practical advantage in our present setting. We therefore retain the original feature representations in the main pipeline. Nevertheless, PCA could become beneficial when scaling to substantially larger surgical video archives, where lower-dimensional embeddings may reduce memory requirements and improve indexing efficiency. A further limitation is that PCA must be fitted on data before use, which introduces an additional training step and therefore departs from the fully training-free formulation of the proposed method.

\subsubsection{Multimodal analysis}
Since Qwen3-VL-8B can generate textual descriptions from video clips, we explored whether automatically generated captions could enhance retrieval. For each clip, the generated caption was combined with the video input to obtain a multimodal feature representation. Results reported in \autoref{tab:results_bern}, \ref{tab:results_stras} and \ref{tab:results_multi} show a consistent performance decrease compared with video-only features. The generated captions were often highly similar across clips and lacked sufficient surgical specificity, likely introducing redundant information and weakening the discriminative power of the visual representation. This limitation is consistent with previous work highlighting the difficulty of verbally describing fine-grained surgical activity by general vision-language models~\cite{chen2023surgical}.

\subsubsection{Error Analysis}
We further examined the class-wise composition of the top-10 retrieved clips on BernByPass70. Representative results are reported in \autoref{tab:bern_error_summary}, while the complete numerical breakdown is provided in the Supplementary Material. The main error patterns are discussed below.
At the phase level, P4 (\textit{Gastrojejunal anastomosis}, P=phase) and P8 (\textit{Jejunojejunal anastomosis}) are retrieved most reliably, but are also predominantly confused with each other. Other phases involving anastomotic, jejunal, or closure-related content are likewise frequently retrieved as P4 or P8. This indicates that the representation captures the shared visual and procedural characteristics of these activities, but is less effective at distinguishing their precise anatomical location. Conversely, generic or heterogeneous phases, such as P10 (\textit{Cleaning and coagulation}) and P12 (\textit{Other intervention}), exhibit low retrieval performance because their visual content can vary substantially and overlap with multiple parts of the procedure. Rare phases are further affected by the limited number of representative clips.
The step-level analysis reveals a similar pattern. S19 (\textit{Gastrojejunal defect closure}, S=step) and S33 (\textit{Jejunojejunal defect closure}) are the most reliably retrieved steps and are primarily confused with each other. Their reciprocal confusion suggests that the encoder recognizes the common closure maneuver and its associated instrument configuration, but does not always distinguish whether it is performed at the gastrojejunal or jejunojejunal site. In contrast, generic labels such as S0 (\textit{Null step}), S39 (\textit{Hemostasis}), and S40 (\textit{Irrigation aspiration}) are broadly distributed across the procedure and lack a distinctive visual signature, resulting in substantially lower retrieval performance.
The joint phase--step analysis further shows that the errors are not explained only by identical steps occurring in different phases. Many queries are instead mapped to visually dominant combinations, particularly P4/S19 and P8/S33, even when both the phase and step differ from the query. This suggests that the embeddings rely strongly on the global appearance of the operative field, including anatomy, instrument arrangement, and recurrent motion patterns, rather than on fine-grained action semantics alone. The prevalence of these combinations in the dataset may also contribute to their behavior as attractors in the feature space.
Overall, the error analysis indicates that the model captures meaningful procedural similarity but remains less sensitive to subtle anatomical and action-specific distinctions. Consequently, some retrievals considered incorrect according to the annotations may still depict a closely related maneuver performed at a different anatomical site, and may therefore retain practical relevance for content-based surgical video search, as suggested by the results from the PNSPD analysis from direct surgeons evaluation.

\begin{table*}[t]
    \centering
    \tiny
    \caption{Representative class-wise retrieval patterns on BernByPass70
    using V-JEPA2 Huge with \texttt{FlatL2}. The query column reports the
    class label, number of query clips, and mean percentage of correctly
    labeled clips in the top-10 retrieved results. The remaining columns
    report the three most frequent incorrect labels and their mean percentages.
    The complete class-wise analysis is provided in the Supplementary Material.}
    \label{tab:bern_error_summary}
    \setlength{\tabcolsep}{4pt}
    \renewcommand{\arraystretch}{1.15}

    \begin{tabular}{p{0.26\textwidth}p{0.225\textwidth}p{0.225\textwidth}p{0.225\textwidth}}
        \hline
        \textbf{Query ($N_q$, Correct)} &
        \textbf{Top Error 1} &
        \textbf{Top Error 2} &
        \textbf{Top Error 3} \\
        \hline

        \multicolumn{4}{l}{\textbf{Phase}} \\

        P4 (Gastrojejunal anastomosis, 865, 71.9\%) &
        P8 (Jejunojejunal anastomosis, 16.1\%) &
        P2 (Gastric pouch creation, 5.8\%) &
        P3 (Omentum division, 1.2\%) \\

        P5 (Anastomosis test, 22, 8.2\%) &
        P4 (Gastrojejunal anastomosis, 28.6\%) &
        P8 (Jejunojejunal anastomosis, 28.2\%) &
        P2 (Gastric pouch creation, 14.1\%) \\

        P6 (Jejunal separation, 66, 21.1\%) &
        P8 (Jejunojejunal anastomosis, 41.4\%) &
        P4 (Gastrojejunal anastomosis, 21.7\%) &
        P2 (Gastric pouch creation, 8.6\%) \\

        P7 (Petersen space closure, 6, 3.3\%) &
        P8 (Jejunojejunal anastomosis, 40.0\%) &
        P4 (Gastrojejunal anastomosis, 30.0\%) &
        P2 (Gastric pouch creation, 10.0\%) \\

        P8 (Jejunojejunal anastomosis, 607, 74.4\%) &
        P4 (Gastrojejunal anastomosis, 13.3\%) &
        P6 (Jejunal separation, 4.6\%) &
        P2 (Gastric pouch creation, 3.5\%) \\

        P10 (Cleaning \& coagulation, 92, 1.6\%) &
        P4 (Gastrojejunal anastomosis, 29.9\%) &
        P1 (Preparation, 29.7\%) &
        P2 (Gastric pouch creation, 15.2\%) \\

        P12 (Other intervention, 76, 11.4\%) &
        P2 (Gastric pouch creation, 32.8\%) &
        P1 (Preparation, 19.5\%) &
        P8 (Jejunojejunal anastomosis, 15.9\%) \\

        \hline
        \multicolumn{4}{l}{\textbf{Step}} \\

        S0 (Null step, 167, 8.0\%) &
        S2 (Trocar placement, 17.5\%) &
        S5 (Lesser curve dissection, 9.9\%) &
        S33 (Jejunojejunal defect closure, 7.4\%) \\

        S19 (Gastrojejunal defect closure, 567, 73.9\%) &
        S33 (Jejunojejunal defect closure, 9.7\%) &
        S30 (Alimentary limb measurement, 1.9\%) &
        S26 (Gastrojejunal anastomosis reinforcement, 1.6\%) \\

        S33 (Jejunojejunal defect closure, 405, 72.8\%) &
        S19 (Gastrojejunal defect closure, 7.4\%) &
        S20 (Mesenteric opening, 3.0\%) &
        S30 (Alimentary limb measurement, 2.8\%) \\

        S39 (Hemostasis, 18, 1.7\%) &
        S19 (Gastrojejunal defect closure, 43.9\%) &
        S11 (Gastric opening, 8.9\%) &
        S33 (Jejunojejunal defect closure, 7.2\%) \\

        S40 (Irrigation aspiration, 46, 5.4\%) &
        S19 (Gastrojejunal defect closure, 33.9\%) &
        S5 (Lesser curve dissection, 6.5\%) &
        S7 (Retrogastric dissection, 5.9\%) \\

        \hline
        \multicolumn{4}{l}{\textbf{Joint phase--step}} \\

        P6/S21 (Jejunal separation / Jejunal transection,
        23, 7.0\%) &
        P8/S33 (Jejunojejunal anastomosis /
        Jejunojejunal defect closure, 33.5\%) &
        P4/S19 (Gastrojejunal anastomosis /
        Gastrojejunal defect closure, 13.9\%) &
        P4/S18 (Gastrojejunal anastomosis /
        Gastrojejunal stapling, 10.4\%) \\

        P10/S40 (Cleaning \& coagulation /
        Irrigation aspiration, 8, 3.8\%) &
        P4/S19 (Gastrojejunal anastomosis /
        Gastrojejunal defect closure, 46.2\%) &
        P2/S5 (Gastric pouch creation /
        Lesser curve dissection, 5.0\%) &
        P2/S7 (Gastric pouch creation /
        Retrogastric dissection, 5.0\%) \\

        \hline
    \end{tabular}
\end{table*}


\subsection{Cholec80 and PNSPD analysis}
To evaluate the generalization of the selected retrieval configuration, we applied V-JEPA2 Huge with FlatL2 to the Cholec80 dataset without any additional training or adaptation. As shown in Table~\ref{tab:results_cholec}, the proposed configuration substantially outperforms random retrieval across all metrics and has similar performance to what we have obtained for MultiByPass140 dataset, showing the configuration transfers effectively to a different surgical dataset and procedure.

Since PNSPD does not provide temporal phase or step annotations as in the public datasets, expert surgeons selected 10 clinically salient moments from two procedures, which were extracted as 30-s query clips. For each query, we retrieved the top-5 most similar clips and presented them to the surgeons for qualitative validation. Each retrieved clip was rated on a 5-point Likert scale according to its clinical relevance to the query, where 1 indicated no meaningful similarity and 5 indicated a highly relevant match. The resulting mean relevance score was \textbf{TODO}/5. The expert assessment confirmed that the retrieved clips were clinically relevant to the corresponding queries and, in several cases, showed similar operative situations or maneuvers. The surgeons also highlighted the practical value of the system for rapidly identifying comparable cases and for inspecting the temporal continuation of a retrieved clip to understand how a similar situation evolved in a previous procedure. This capability was considered particularly useful both for intraoperative reference and for surgical learning, where retrieved examples can provide contextual information beyond the query moment itself.

\begin{table}[t]
    \centering
    \scriptsize
    \caption{Evaluation of the best configuration against random on the Cholec80 dataset.}
    \label{tab:results_cholec}
    \begin{tabular}{lccccc}
        \hline
        \textbf{Encoder} & \textbf{Similarity} & \textbf{P@5} & \textbf{mAP@5} & \textbf{P@10} & \textbf{mAP@10} \\
        \hline
         Random & -- & 0.31  & 0.20 & 0.31 & 0.17 \\
        V-JEPA2 Huge & FlatL2 & \textbf{0.59} & \textbf{0.50} & \textbf{0.57} & \textbf{0.46} \\
        
    \end{tabular}
    
\end{table}

\subsection{Real-time performance analysis}
\begin{figure}
    \centering
    \includegraphics[width=\linewidth]{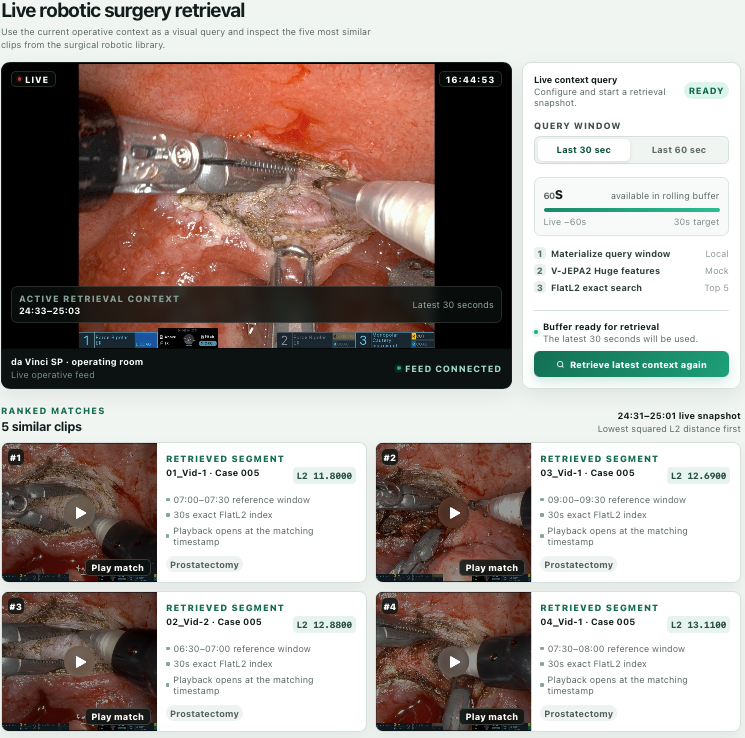}
    \caption{SurgiMatch web application for live daVinci SP video streaming and real-time similarity-based retrieval of surgical clips from the FAISS index.}
    \label{fig:live}
\end{figure}

Real-time performance was evaluated using the PNSPD dataset and the \textit{SurgiMatch} web application. The platform supports both offline and live retrieval. In the offline setting, users can provide either a 30-s query clip or a complete video and select the temporal position from which similar clips should be retrieved. In the live setting, \textit{SurgiMatch} receives and displays the surgical video stream and allows the user to retrieve matches for the most recent 30~s of video, as shown in \autoref{fig:live}. Retrieved results include the source video, corresponding timestamp, and L2 distance. Selecting a result directly opens the archived video at the retrieved timestamp, while allowing navigation around the matched interval. 

We separately evaluated the latency introduced by FAISS retrieval and by video feature extraction. FAISS was executed exclusively on the CPU. Using the PNSPD index containing 2,527 clips, exact retrieval required only $0.17 \pm 0.009$~ms (mean $\pm$ std). To evaluate scalability, we additionally augmented the index with 50,000 synthetic feature vectors, resulting in 52,527 indexed vectors. Despite the approximately $20\times$ increase in index size, retrieval remained fast at $3.76 \pm 0.23$~ms on a 2024 MacBook Pro equipped with an Apple M4 Pro processor. These results indicate that, at the evaluated scale, FAISS search contributes negligibly to the overall query latency even when executed entirely on CPU. The main computational cost is instead associated with V-JEPA2 Huge feature extraction. Processing a 30-s clip required $13.23 \pm 0.52$~s on CPU and $10.43 \pm 0.08$~s using Apple MPS acceleration. On an NVIDIA A100 40~GB GPU, the same operation required only $1.21 \pm 0.001$~s. Therefore, the retrieval backend itself is not the limiting factor for live operation; rather, system latency is dominated by video encoding. With GPU acceleration, the complete query representation can be generated within approximately 1.2~s, supporting interactive retrieval from a 30-s surgical video window.

\section{Conclusions}

In this work, we proposed a training-free framework for surgical video-to-video retrieval based on pretrained video foundation models and FAISS similarity search. We evaluated multiple video encoders and retrieval configurations on Cholec80, MultiByPass140, and our private PNSPD dataset, showing that meaningful surgical similarities can be retrieved without task-specific training on the target datasets. Among the evaluated configurations, V-JEPA2 Huge with FlatL2 provided the strongest overall performance. We further integrated the framework into \textit{SurgiMatch}, a web-based platform supporting both offline and live retrieval from surgical video streams. Our real-time analysis showed that FAISS retrieval introduces negligible latency, while feature extraction remains the main computational bottleneck, reaching approximately 1.2~s per 30-s clip using GPU acceleration.

Despite these results, some limitations remain. The evaluated datasets cover a relatively limited number of procedures and surgical domains, and their overall scale remains modest compared with the volume of surgical video that could be available in real clinical archives. Future work will focus on evaluating the system on substantially larger surgical archives, potentially comprising years of recorded procedures, to assess retrieval scalability and clinical usefulness at realistic institutional scale. We also plan to investigate retrieval across multiple surgical procedures and specialties, rather than restricting the search space to a single procedure type. While procedure-specific retrieval remains valuable for providing highly relevant references to surgeons, cross-procedure retrieval could reveal common anatomical configurations, operative maneuvers, or challenging situations and further explore the generalization capabilities of foundation video representations for surgical applications.

\bibliographystyle{IEEEtran}
\bibliography{references}

\end{document}